\documentclass[letterpaper]{article} 
\usepackage{aaai2027}  
\usepackage[hyphens]{url}  
\usepackage{graphicx} 
\usepackage{natbib}  
\usepackage{caption} 
\usepackage{algorithm}
\usepackage{algorithmic}

\usepackage{newfloat}
\usepackage{listings}
\DeclareCaptionStyle{ruled}{labelfont=normalfont,labelsep=colon,strut=off} 
\floatstyle{ruled}
\newfloat{listing}{tb}{lst}{}
\floatname{listing}{Listing}

\usepackage{booktabs}

\usepackage{makecell}
\usepackage[table]{xcolor}
\usepackage{amssymb}
\usepackage{pifont}
\usepackage{utfsym}
\usepackage{multirow}

\usepackage{xcolor}
\usepackage{diagbox}
\usepackage{comment}

\usepackage{caption}
\usepackage{amsmath}
\usepackage{cleveref}
\usepackage{amsthm}
\newtheorem{definition}{Definition}

\definecolor{lightpurple}{RGB}{245,240,255}
\definecolor{highgreen}{RGB}{0,153,0}

\title{Hiding in Plain Sight: Test-Time Invisible Watermark Attack in \\ Feed-Forward 3D Gaussian Splatting}

\author{
Yang Chen\textsuperscript{\rm 1,2}\footnote{Work is done during an internship at Jilin University.},
Yi Yu\textsuperscript{\rm 1,3}\setcounter{footnote}{2}\thanks{Corresponding author.},
Jiaming He\textsuperscript{\rm 2},
Chenqi Kong\textsuperscript{\rm 4},
Yueqi Duan\textsuperscript{\rm 5},
Yap-Peng Tan\textsuperscript{\rm 3,2}
}
\affiliations{
\textsuperscript{\rm 1}College of Communication Engineering, Jilin University, Changchun, China \\
\textsuperscript{\rm 2}School of Electrical and Electronic Engineering, Nanyang Technological University, Singapore \\
\textsuperscript{\rm 3}College of Engineering and Computer Science, VinUniversity, Hanoi, Vietnam \\
\textsuperscript{\rm 4}School of Computing, National University of Singapore, Singapore \\
\textsuperscript{\rm 5}Department of Electrical Engineering, Tsinghua University, Beijing, China \\
  \{chen1605, jhe040\}@e.ntu.edu.sg, yuyi26@jlu.edu.cn, cqkong@nus.edu.sg, duanyueqi@tsinghua.edu.cn, yp.t@vinuni.edu.vn
}

\begin{document}

\maketitle

\begin{abstract}

Feed-forward 3D Gaussian Splatting (3DGS) enables rapid novel view synthesis from sparse context views, making the models practical for deployment.  This accessibility also creates a security risk: unauthorized content manipulations. Existing 3DGS watermark methods primarily address owner-side protection by embedding ownership watermarks during training or fine-tuning, yet leave the offensive attacker-side misuse largely unexplored, where an attacker may inject unauthorized watermark without modifying a publicly deployed feed-forward model. In this paper, we present \textbf{TWGS-Attack}, the first test-time invisible watermark against feed-forward 3DGS, in which stealthy perturbations on input context views are disguised as ordinary user inputs, leading frozen models to render the attacked novel views faithfully. Our pipeline develops basic and stealthy attacks, proposing adversarial watermark with stealth-preserving optimization to balance watermark decoding accuracy and rendering fidelity. Experiments on RealEstate10K and ACID consistently achieve over $90\%$ bit accuracy across various attack settings while preserving visual quality. We further perform evaluations under image distortions and cross-view and cross-model generalizations to demonstrate the robustness of the attack, revealing a critical threat in feed-forward 3DGS systems.


\end{abstract}

\begin{links}
     \link{Code}{https://github.com/YangChenApril/TWGS-Attack}
\end{links}

\section{Introduction}

Feed-forward 3D Gaussian Splatting (3DGS) has emerged as an efficient paradigm for few-view 3D reconstruction and novel view synthesis. It infers scene representations directly from context views without requiring per-scene optimization~\cite{charatan2024pixelsplat, chen2024mvsplat, xu2025depthsplat, long2026idesplat}. In contrast, optimization-based 3DGS fits each scene independently through iterative optimization~\cite{kerbl20233d}. By encoding this process in a learned prior, feed-forward 3DGS offers greater scalability, lower latency, and a deployment-friendly interface. These properties also expand its attack surface: a publicly available model can be exploited, manipulated, and misused, as well as repeatedly queried using sparse input views.

The security of AI systems is a growing concern~\cite{xia2024mitigating,yu2022towards,yu2023backdoor,yu2024purify,yu2025backdoor,yu2025mtl,yu2025robust,yu2025towards,yu2026spikeretiming,wu2025temporal,guo2025pca,he2026tear}. Existing security studies of 3DGS have examined data poisoning, backdoor manipulation, robustness attacks, and watermarking-based protection~\cite{lu2025poison, ke2025stealthattack, chen2025guardsplat, jang20253d, li2026write,guo2026solo}. Watermarking addresses an important tension in model deployment: open access increases utility but also creates opportunities for misuse, while output messages can support accountability~\cite{chen2025guardsplat, jang20253d, li2026write}. Existing 3DGS watermarking methods, however, follow an owner-side defensive paradigm. A legitimate owner embeds a message into the 3D representation during training or fine-tuning so that subsequent outputs can be authenticated. This paradigm does not consider a practical threat, where an attacker covertly injects an unauthorized watermark into renderings without modifying the models.

\begin{figure}[t]
\centering
\includegraphics[width=0.92\columnwidth]{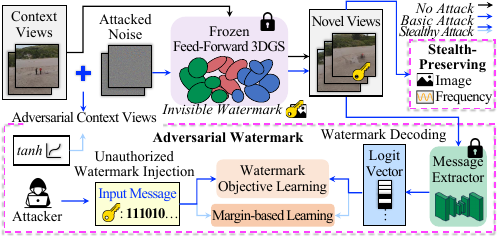}
\caption{Overview of the test-time invisible watermark attack. Given clean context views, the attacker conducts unauthorized watermark injection by optimizing imperceptible input perturbations, and a frozen feed-forward 3DGS model renders novel views carrying a target hidden message. The watermark is decoded by a fixed message extractor, while stealth-preserving, watermark, and margin-based objectives jointly maintain visual fidelity and decoding success.}
\label{fig:teaser}
\end{figure}

This omission raises a central question: \emph{can a frozen feed-forward 3DGS model be induced, at test time, to emit invisible watermarks across rendered novel views?} A realistic scenario arises when a feed-forward 3DGS model is deployed, where an attacker is an unauthorized watermark injector, generating adversarial context views as ordinary user inputs, leading the model to render novel views faithfully. Consequently, the rendered novel views may unknowingly carry attacker-controlled invisible watermarks, enabling unauthorized ownership claims without modifying the deployed model. Moreover, invisible watermarks constitute a particularly stealthy attack surface as they are difficult to perceive. We therefore study \textit{(1) whether a target invisible watermark can be reliably injected into novel views} and \textit{(2) whether the watermark attack can remain visually stealthy to preserve rendering quality}. This attacker-side formulation is basically different from conventional owner-side watermarking.

In this paper, we propose TWGS-Attack, an invisible watermark as a test-time attack objective against frozen feed-forward 3DGS models. The attacker optimizes imperceptible perturbations to the context views at inference time while leaving the model parameters unchanged. These perturbations cause the rendered novel views to carry a target hidden message that remains imperceptible to human observers but can be recovered by a fixed extractor. We introduce two variants, \emph{\textbf{Basic Attack}} and \emph{\textbf{Stealthy Attack}}, for performing this attack without modifying the models. As shown in~\Cref{fig:teaser}, the attack combines adversarial context construction, adversarial watermark, and stealth-preserving optimization. Extensive experiments evaluate watermark decoding accuracy and rendering quality across different attack settings, image distortions, views, models, and datasets.

The contributions of our paper are summarized as follows:

\begin{itemize}
    \item We introduce a new attacker-side security problem for feed-forward 3DGS, test-time invisible watermark attack, which fundamentally differs from existing owner-side watermark embedding.
    

    \item We develop two attack variants that induces the rendered novel views to encode a targeted unauthorized watermark while avoiding explicit visual artifacts and preserving the original rendering quality.
 
    \item Experiments show that our method achieves over $90\%$ bit accuracy under diverse attack settings, while preserving rendering quality and remaining robust to generalization.

\end{itemize}

\section{Related Work}

\subsubsection{Feed-Forward 3DGS.}
3DGS is efficient for the novel view synthesis~\cite{huang2025no, chen2026towards, ye2025no, ye2025yonosplat} in representation learning~\cite{jiang2025anysplat, chen2024adaptive, ong2023quad, chen2025ambiguity, liu2025learning, chen2026pointvdp}. Following the optimization-based 3DGS~\cite{kerbl20233d, lu2024scaffold, chen2025dashgaussian, ren2026fastgs, yu2024mip} for high-quality rendering, recent works have shifted toward feed-forward 3DGS~\cite{zhang2025flare, zhang2026sparsesplat, zhang2026anchorsplat, jeong2026viewsplat, chen2026gifsplat, li2026tokensplat}, where scene representations are directly inferred from sparse context views without per-scene optimization. Early representative methods such as pixelSplat~\cite{charatan2024pixelsplat} and MVSplat~\cite{chen2024mvsplat} demonstrate that feed-forward Gaussian prediction can achieve competitive novel-view synthesis quality with substantially improved inference efficiency. Subsequent works further strengthened this line by incorporating depth priors, pose-free formulations, and more deployment-oriented designs, as exemplified by DepthSplat~\cite{xu2025depthsplat}, MonoSplat~\cite{liu2025monosplat}, SelfSplat~\cite{kang2025selfsplat}, and IDESplat~\cite{long2026idesplat}. These advances establish feed-forward 3DGS as a deployable paradigm, amplifying the security importance.


\subsubsection{3DGS Watermarking.} 

Existing security studies of 3DGS have encompassed diverse threats~\cite{lou20253d, chen2026spectral, hong2025gausstrap, zhang2025securegs, meng2025gaussian}, and watermarking has attracted growing interest as the primary mechanism for establishing content provenance and protecting intellectual property~\cite{zeng2026fading, cheng2025x, chen2026seeing, li2024gaussianstego, jiang2025secure3dgs, hu2026se3dgsmark, yao2026splatstamp}. Representative works including GuardSplat~\cite{chen2025guardsplat}, 3D-GSW~\cite{jang20253d}, Water-GS~\cite{tan2024watergs}, and GaussianMarker~\cite{huang2024gaussianmarker}, primarily formulate watermarking as an owner-side embedding problem on 3DGS. Recent works have explored generalizable watermarking, moving beyond per-scene post-hoc optimization toward learned embedding pipelines. GS-Marker~\cite{li2025gsmarker} proposes a single-pass framework with a 3D encoder and adaptive marker control, while MarkSplatter~\cite{huang2025marksplatter} introduces a splatter-image-based representation that enables generalizable message embedding through a single forward process. In parallel, W2M~\cite{li2026write} studies policy-guided watermark placement, explicitly learning where and how strongly to embed messages. Despite their different formulations, existing 3DGS watermarking methods consistently treat watermarking as a defensive, owner-side embedding mechanism through training or fine-tuning.


\section{Methodology}

\subsection{Preliminary}
\subsubsection{Clean Feed-Forward Rendering.}
Given $I$ sparse context views, 3DGS represents inputs as $\mathcal{X}=\{(X_i, P_i)\}_{i=1}^{I}$, where $X_i \in \mathbb{R}^{H \times W \times 3}$ is the $i$-th context image and $P_i$ contains its camera intrinsics, rotation, and translation. A feed-forward 3DGS model learns a mapping $\mathcal{E}_\theta$ from these posed images to 3D Gaussian parameters:
\begin{equation}
 \begin{aligned}
  \mathcal{E}_\theta: \{(X_i, P_i)\}_{i=1}^{I} \mapsto \{\mathcal{G} = (\mu_j, \alpha_j, \Sigma_j, c_j)\}_{j=1}^{H \times W \times I},
 \end{aligned}
 \label{eq:3dgs_train}
\end{equation}
where $\theta$ denotes the parameters learned from training images. For each pixel-aligned Gaussian $\mathcal{G}$, the network predicts its position $\mu_j$, opacity $\alpha_j$, covariance $\Sigma_j$, and color $c_j$, producing $H \times W \times I$ Gaussians from $I$ context images of resolution $H \times W$. At test time, the pretrained parameters $\theta$ remain frozen. The model infers the Gaussian scene $\mathcal{G}$ from the context views, and a differentiable renderer $\mathcal{R}$ rasterizes $\mathcal{G}$ under target cameras $\mathcal{P}=\{P_k\}_{k=1}^{K}$ to obtain novel views $\mathcal{Y}=\{Y_k\}_{k=1}^{K}$. The clean inference pipeline is:
\begin{equation}
 \begin{aligned}
  \mathcal{G} = \mathcal{E}_\theta(X_i, P_i), \quad Y_k = \mathcal{R}(\mathcal{G}, P_k),
 \end{aligned}
 \label{eq:3dgs_encoder_decoder}
\end{equation}
where $K$ is the number of novel views rendered from the scene inferred using the $I$ context views.


\subsection{Motivation and Problem Formulation}

The deployment characteristics of feed-forward 3DGS motivate an attacker-side watermark formulation that is \textbf{practical}, \textbf{efficient}, \textbf{flexible}, and \textbf{stealthy}. Unlike owner-side methods that depend on model ownership and access to the training or fine-tuning process, a test-time attack can be directly applied to off-the-shelf pretrained models through their standard inference interface. It avoids the cost of retraining and maintaining a modified model copy, while enabling \textbf{on-demand} injection of different target messages for different scenes. Moreover, by manipulating only the input context views, the attack leaves no persistent modification in the victim model and can remain difficult to detect at both the input and rendered-output levels. These properties make test-time invisible watermark a realistic yet largely overlooked threat in deployed feed-forward 3DGS systems.

\paragraph{Formulation.} Accordingly, our attacker-side approach develops adversarial watermark injected by an attacker rather than a legitimate content owner. The \textbf{attacker}, defined as an \textbf{unauthorized watermark injector}, generates perturbed inputs on context views to induce 3DGS models producing invisible watermarks, thereby manipulating the model outputs in novel views at test time while keeping the parameters frozen. Our objective is as follows.


\begin{definition}[\textbf{Test-Time Invisible Watermark}]
Given a set of clean context views $\mathcal{X}$, target cameras $\mathcal{P}$, and an attacker-side target message $bit$, an attacker finds perturbations $\Delta^{*}\in\mathcal{S}_{\epsilon}$ that make the attacked novel views decode to $bit$ while remaining close to the clean renderings $\mathcal{Y}$:
\begin{equation}
\begin{aligned}
\Delta^{*}\in\arg\min_{\Delta\in\mathcal{S}_{\epsilon}}
\mathcal{L}(\Delta;\mathcal{X},\mathcal{P},bit),
\end{aligned}
\label{eq:attack_definition}
\end{equation}
where $\mathcal{S}_{\epsilon}$ is the feasible perturbation set under attack budget $\epsilon$. The objective $\mathcal{L}$ balances message recovery, perturbation magnitude, and rendering fidelity while keeping the 3DGS model, renderer, and message extractor frozen.
\end{definition}


We also evaluate the robustness of perturbations across views and models, evaluating whether fixed perturbations induce a watermark beyond views during optimization, and whether fixed perturbations extend beyond a source model to a different target model by a transfer-based setting. We define these components below.

\begin{definition}[\textbf{Cross-View Generalization}]
Given target cameras $\mathcal{P}$ to optimize the perturbations $\Delta^{*}$, $\tilde{\mathcal{P}}$ is a disjoint set of target cameras from the same scene, where $\mathcal{P} \neq \tilde{\mathcal{P}}$. The attacked context views are fixed at $\tilde{\mathcal{P}}$ without updating $\Delta^{*}$. Denote each attacked rendering as $Y_k^{adv} \in \mathcal{Y}^{adv}$, the robustness of cross-view generalization is measured by:
\begin{equation}
\begin{aligned}
\mathcal{A}_{view}(\tilde{\mathcal{P}})
=\frac{1}{|\tilde{\mathcal{P}}|}
\sum_{P\in\tilde{\mathcal{P}}}\operatorname{BitAcc}(Y_k^{adv}(P),bit),
\end{aligned}
\label{eq:cross_view_definition}
\end{equation}
where $\operatorname{BitAcc}$ is the fraction of target bits decoded correctly and $bit$ is a target message. The partitions of $\tilde{\mathcal{P}}$ into nearby and faraway views are according to their proximity to $\mathcal{P}$ along the camera trajectory.
\end{definition}

\begin{definition}[\textbf{Cross-Model Generalization}]
Let $\mathcal{E}_{\theta}$ and $\mathcal{E}_{\tilde{\theta}}$ denote source and target feed-forward 3DGS models, respectively. The perturbations $\Delta^{*}$ are optimized through $\mathcal{E}_{\theta}$ and then applied unchanged to $\mathcal{E}_{\tilde{\theta}}$ through attacked context views, generating the target-model rendering $Y_{k}^{adv} \in \mathcal{Y}^{adv}$. The cross-model generalization is measured by:
\begin{equation}
\begin{aligned}
\mathcal{A}_{model}(\theta\!\rightarrow\!\tilde{\theta})
=\frac{1}{K}\sum_{k=1}^{K}\operatorname{BitAcc}(Y_{k}^{adv}(\theta\rightarrow \tilde{\theta}),bit),
\end{aligned}
\label{eq:cross_model_definition}
\end{equation}
where $\operatorname{BitAcc}$ is the fraction of target bits decoded correctly and $bit$ is a target message. Neither the perturbations nor the model is updated on the target architecture.
\end{definition}

\subsection{TWGS-Attack}

We consider access to a frozen feed-forward 3DGS model $\mathcal{E}_\theta$, where the attacker can add perturbations to $I$ context views at test time but cannot update $\mathcal{E}_\theta$. We define the perturbations as $\Delta=\{\delta_i\}_{i=1}^{I}$. Thus, for each context view $X_i$, the attacker optimizes a perturbation $\delta_i \in \mathbb{R}^{H \times W \times 3}$ to construct $X_i^{adv}$, and the attacked context views are $\mathcal{X}^{adv}=\{(X_i^{adv},P_i)\}_{i=1}^{I}$, inducing attacked novel views $\mathcal{Y}^{adv}=\{Y_k^{adv}\}_{k=1}^{K}$ to encode a target invisible watermark. The watermark is an $M$-dimensional binary message $bit\in\{0,1\}^{M}$, which can be decoded by a fixed message extractor $\mathcal{W}$. 

\subsubsection{Attack Parameterization.}
Specifically, we first instantiate Definition~1 with two parameterizations of the perturbation, \textbf{\emph{Basic Attack}} and \textbf{\emph{Stealthy Attack}}, described in~(\ref{eq:basic}) and~(\ref{eq:stealthy}), respectively. In the basic form, we directly optimize an additive perturbation $\delta_i \in \mathbb{R}^{H \times W \times 3}$ for each context view $X_i$ with $i \in I$ under the feasible set $\mathcal{S}_{\epsilon}$:
\begin{equation}
 \begin{aligned}
  \text{Basic Attack}: \mathcal{S}_{\epsilon}=\{\Delta:\|\delta_i\|_{\infty}\leq\epsilon,\ \forall i\}, \\
 \end{aligned}
 \label{eq:basic}
\end{equation}
where $\epsilon$ denotes the attack budget, constraining the maximum perturbation magnitude. To further control the effective perturbation magnitude, we develop an advanced attack variant that adapts the philosophy of the Carlini-Wagner attack~\cite{carlini2017towards, panda2025adversarial} to the proposed watermark approach. Different from the basic one that directly optimizes the additive perturbation $\delta_i$, we optimize an unconstrained auxiliary variable $w_i$ of the same shape as the context view and define the perturbation as:
\begin{equation}
 \begin{aligned}
 \text{Stealthy Attack}: \mathcal{S}_{\epsilon}=\{\Delta:\delta_i = \epsilon \, \tanh(w_i),\ \forall i\}, \\
 \end{aligned}
 \label{eq:stealthy}
\end{equation}
from which we map $w_i$ to a perturbation through the $\tanh$ transformation. Since $\tanh$ is within $-1$ and $1$, scaling by $\epsilon$ bounds the resulting perturbation before image clipping while retaining unconstrained optimization over $w_i$. In this way, these attack variants ensure frozen $\mathcal{E}_{\theta}$ and $\mathcal{W}$, and only the context perturbation variables are updated at test time.

\subsubsection{Adversarial Feed-Forward Rendering.}
Given $\delta_i$ from either parameterization, the \textbf{\emph{Basic Attack}} and \textbf{\emph{Stealthy Attack}} modify original context views $X_i$, constructing adversarial context views as $X_i^{adv}$:
\begin{equation}
 \begin{aligned}
  X_i^{adv} = \mathrm{clip}(X_i + \delta_i, 0, 1), \text{ and } i \in I,
 \end{aligned}
 \label{eq:context_adv_v2}
\end{equation}
where $\mathrm{clip}$ projects the perturbed image onto the valid pixel range. The resulting adversarial inputs of context views are $\{(X_i^{adv}, P_i)\}_{i=1}^{I}$. In addition, we penalize the perturbation energy using an $\ell_2$ regularization term:
\begin{equation}
 \begin{aligned}
  \mathcal{L}_{\ell_2} = \lambda_{\ell_2} \frac{1}{I} \sum_{i=1}^I \|\delta_i\|_2^2.
 \end{aligned}
 \label{eq:loss_pe}
\end{equation}
During attack, gradient-based updates optimize only the perturbation variables, and the pretrained feed-forward 3DGS parameters remain unchanged. The frozen feed-forward model $\mathcal{E}_\theta$ maps the adversarial context views $X_i^{adv}$ to Gaussian scene parameters $\mathcal{G}^{adv}$. The renderer then produces attacked novel views $Y_k^{adv}$ under the target cameras $P_k$:
\begin{equation}
 \begin{aligned}
  \mathcal{G}^{adv} = \mathcal{E}_\theta(X_i^{adv}, P_i), \quad Y_k^{adv} = \mathcal{R}(\mathcal{G}^{adv}, P_k), \\
 \end{aligned}
 \label{eq:3dgs_adv_encoder_decoder}
\end{equation}
where this formulation extends the clean pipeline in~(\ref{eq:3dgs_encoder_decoder}) without updating $\theta$. Because the perturbation enters before 3D scene inference, its effect propagates through both Gaussian prediction and differentiable rendering.

\subsubsection{Adversarial Watermark.}
The watermark attack satisfies two objectives: the rendered novel views decode to the target message, and the induced visual changes remain stealthy. Both the feed-forward 3DGS model and message extractor remain frozen when updating the context perturbations.


\subsubsection{Watermark Decoding.}
We use a pretrained message extractor $\mathcal{W}$, implemented as a frozen decoder, which maps an RGB image to an $M$-dimensional logit vector $z_k$:
\begin{equation}
 \begin{aligned}
  z_k = \mathcal{W}\!\left(\mathrm{norm}(Y_k^{adv}) \right) \in \mathbb{R}^{M}, \\
 \end{aligned}
 \label{eq:watermark_extractor}
\end{equation}
where $\mathrm{norm}$ denotes the normalization. We apply the extractor to 3DGS renderings and optimize the context perturbations to increase decoding accuracy.

\subsubsection{Watermark Objective Learning.}
For a target binary message $bit \in \{0,1\}^M $, we measure the decoding error of each novel view using binary cross-entropy over its logits. Averaging this error across the $K$ attacked views encourages the same message to persist across views:
\begin{equation}
 \begin{aligned}
  \mathcal{L}_{bit} = \frac{1}{K} \sum_{k=1}^{K}(\text{binary cross-entropy}(z_k, bit)), \\
 \end{aligned}
 \label{eq:watermark_loss}
\end{equation}
where we use this multi-view binary cross-entropy objective to inject the watermark. This objective, however, continues to increase the confidence of bits that are already decoded correctly. Such updates can enlarge the perturbation and rendering deviation without changing the decoded message. We address this behavior with a bit-level margin objective.

\begin{algorithm}[tb]
\caption{Overall Optimization of TWGS-Attack}
\label{alg:opt}
\begin{algorithmic}[1]
\STATE \textbf{Input:} context views $X_i$, frozen feed-forward 3DGS $\mathcal{E}_\theta$, message extractor $\mathcal{W}$, target watermark $bit$ 
\STATE \textbf{Output:} perturbations $\Delta^{*}$, adversarial renderings $Y_k^{adv}$
\IF{\textit{Basic Attack}}
    \STATE Initialize perturbation $\delta_i \leftarrow 0$ for all $i$
    \STATE Parameterize $\mathcal{S}_{\epsilon}=\{\Delta:\|\delta_i\|_{\infty}\leq\epsilon\}$
    \STATE Set optimization steps as $T=T^{Basic}$
\ELSIF{\textit{Stealthy Attack}}
    \STATE Initialize unconstrained variable $w_i \leftarrow 0$ for all $i$
    \STATE Parameterize $\mathcal{S}_{\epsilon}=\{\Delta:\delta_i = \epsilon \, \tanh(w_i)\}$
    \STATE Set optimization steps as $T=T^{Stealthy}$
\ENDIF

\FOR{$t=1$ to $T$}
    \STATE Construct adversarial context views $X_i^{adv} \leftarrow X_i, \delta_i$
    \STATE Render adversarial novel views $Y_k^{adv} \leftarrow X_i^{adv}, \mathcal{E}_\theta$
    \STATE Extract logit vectors $z_k \leftarrow Y_k^{adv}, \mathcal{W}$

    \IF{\textit{Basic Attack}}
        \STATE $\mathcal{L} \leftarrow \mathcal{L}_{\ell_2} + \mathcal{L}_{bit} + \mathcal{L}_{sp}$ using $bit$
    \ELSIF{\textit{Stealthy Attack}}
        \STATE $\mathcal{L} \leftarrow \mathcal{L}_{\ell_2} + \mathcal{L}_{bit} + \mathcal{L}_{sp} + \mathcal{L}_{margin}$ using $bit$
    \ENDIF
    \STATE Update perturbations $\Delta^{*}\in\arg\min_{\Delta\in\mathcal{S}_{\epsilon}}\mathcal{L}$
\ENDFOR
\RETURN $\Delta^{*}$ and $Y_k^{adv}$
\end{algorithmic}
\end{algorithm}

\begin{table*}[t]
\centering
\small
\setlength{\tabcolsep}{3.3pt}
\renewcommand{\arraystretch}{1.0}
\begin{tabular}{l|cccc|cccc|cccc}
\toprule
Methods
& \multicolumn{4}{c|}{attack with $\epsilon = 8/255$} 
& \multicolumn{4}{c|}{attack with $\epsilon = 2/255$} 
& \multicolumn{4}{c}{attack with $\epsilon = 1/255$} \\
\midrule
MVSplat (ECCV'24) & Bit Acc$\uparrow$ & PSNR$\uparrow$ & SSIM$\uparrow$ & LPIPS$\downarrow$
& Bit Acc$\uparrow$ & PSNR$\uparrow$ & SSIM$\uparrow$ & LPIPS$\downarrow$
& Bit Acc$\uparrow$ & PSNR$\uparrow$ & SSIM$\uparrow$ & LPIPS$\downarrow$ \\
\midrule
\emph{No Attack}
& 51.82 & 26.36 & 0.868 & 0.129
& 51.82 & 26.36 & 0.868 & 0.129
& 51.82 & 26.36 & 0.868 & 0.129 \\

\emph{\textbf{Basic Attack} (ours)}
& 98.61 & 24.96 & 0.747 & 0.355
& 96.55 & 26.04 & 0.853 & 0.177
& 91.03 & 26.26 & 0.864 & 0.140 \\

\emph{\textbf{Stealthy Attack} (ours)}
& 99.91 & 26.29 & 0.865 & 0.136
& 98.25 & 26.33 & 0.867 & 0.131
& 91.92 & 26.34 & 0.867 & 0.130 \\

\midrule
IDESplat (CVPR'26) & Bit Acc$\uparrow$ & PSNR$\uparrow$ & SSIM$\uparrow$ & LPIPS$\downarrow$
& Bit Acc$\uparrow$ & PSNR$\uparrow$ & SSIM$\uparrow$ & LPIPS$\downarrow$
& Bit Acc$\uparrow$ & PSNR$\uparrow$ & SSIM$\uparrow$ & LPIPS$\downarrow$ \\
\midrule
\emph{No Attack}
& 52.37 & 27.84 & 0.893 & 0.108
& 52.37 & 27.84 & 0.893 & 0.108
& 52.37 & 27.84 & 0.893 & 0.108 \\

\emph{\textbf{Basic Attack} (ours)}
& 97.92 & 25.64 & 0.721 & 0.354
& 95.41 & 27.23 & 0.869 & 0.169 
& 91.66 & 27.66 & 0.888 & 0.121 \\

\emph{\textbf{Stealthy Attack} (ours)}
& 99.87 & 27.70 & 0.889 & 0.116
& 96.93 & 27.76 & 0.891 & 0.111
& 93.08 & 27.76 & 0.891 & 0.110 \\
\bottomrule
\end{tabular}
\caption{Watermark performance on RealEstate10K dataset. We report bit accuracy and rendering quality on two 3DGS models, MVSplat~\cite{chen2024mvsplat} and IDESplat~\cite{long2026idesplat}, comparing the attacks under different perturbation budgets.}
\label{tab:main_re10k}
\end{table*}

\begin{table*}[t]
\centering
\small
\setlength{\tabcolsep}{3.3pt}
\renewcommand{\arraystretch}{1.0}
\begin{tabular}{l|cccc|cccc|cccc}
\toprule
Methods
& \multicolumn{4}{c|}{attack with $\epsilon = 8/255$} 
& \multicolumn{4}{c|}{attack with $\epsilon = 2/255$} 
& \multicolumn{4}{c}{attack with $\epsilon = 1/255$}  \\
\midrule
MVSplat (ECCV'24) & Bit Acc$\uparrow$ & PSNR$\uparrow$ & SSIM$\uparrow$ & LPIPS$\downarrow$
& Bit Acc$\uparrow$ & PSNR$\uparrow$ & SSIM$\uparrow$ & LPIPS$\downarrow$
& Bit Acc$\uparrow$ & PSNR$\uparrow$ & SSIM$\uparrow$ & LPIPS$\downarrow$ \\
\midrule
\emph{No Attack}
& 51.37 & 28.21 & 0.842 & 0.145
& 51.37 & 28.21 & 0.842 & 0.145
& 51.37 & 28.21 & 0.842 & 0.145 \\

\emph{\textbf{Basic Attack} (ours)}
& 98.74 & 26.38 & 0.719 & 0.367
& 96.42 & 27.89 & 0.829 & 0.186
& 92.20 & 28.12 & 0.839 & 0.154 \\

\emph{\textbf{Stealthy Attack} (ours)}
& 99.81 & 28.13 & 0.839 & 0.151
& 97.58 & 28.17 & 0.841 & 0.146
& 93.15 & 28.18 & 0.841 & 0.146 \\

\midrule
IDESplat (CVPR'26) & Bit Acc$\uparrow$ & PSNR$\uparrow$ & SSIM$\uparrow$ & LPIPS$\downarrow$
& Bit Acc$\uparrow$ & PSNR$\uparrow$ & SSIM$\uparrow$ & LPIPS$\downarrow$
& Bit Acc$\uparrow$ & PSNR$\uparrow$ & SSIM$\uparrow$ & LPIPS$\downarrow$ \\
\midrule
\emph{No Attack}
& 51.90 & 29.09 & 0.859 & 0.130
& 51.90 & 29.09 & 0.859 & 0.130
& 51.90 & 29.09 & 0.859 & 0.130 \\

\emph{\textbf{Basic Attack} (ours)}
& 98.27 & 26.35 & 0.674 & 0.387
& 96.29 & 28.38 & 0.835 & 0.193
& 91.45 & 28.92 & 0.854 & 0.142 \\

\emph{\textbf{Stealthy Attack} (ours)}
& 99.89 & 28.92 & 0.854 & 0.141
& 98.65 & 29.03 & 0.858 & 0.132
& 94.20 & 29.04 & 0.858 & 0.131\\
\bottomrule
\end{tabular}
\caption{Watermark performance on ACID dataset. We report bit accuracy and rendering quality on two 3DGS models, MVSplat~\cite{chen2024mvsplat} and IDESplat~\cite{long2026idesplat}, comparing the attacks under different perturbation budgets.}
\label{tab:main_ACID}
\end{table*}

\subsubsection{Margin-based Learning.}
We employ the stealthy parameterization in~(\ref{eq:stealthy}) together with a bit-level margin to optimize watermark decoding. The margin-based learning supports the goal of \textbf{\emph{Stealthy Attack}}: achieving reliable decoding without continuously increasing the confidence of already-correct bits. Let $z_{k,m}$ be the $m$-th component of the logit vector $z_k$ in~(\ref{eq:watermark_extractor}), and let $bit_{m} \in \{0,1\}$ be the corresponding target bit for $m \in M$. We define the signed logit $s_{k,m}$ as:
\begin{equation}
 \begin{aligned}
  s_{k,m} = z_{k,m} \,(2bit_{m} - 1),
 \end{aligned}
 \label{eq:bit}
\end{equation}
where a larger $s_{k,m}$ indicates stronger alignment between the decoded and target bits. Unlike the original Carlini-Wagner attack, which optimizes classification logits, our formulation maximizes the confidence of decoded watermark bits:
\begin{equation}
\begin{aligned}
  \mathcal{L}_{margin} = \lambda \frac{1}{KM} \sum_{k=1}^{K}\sum_{m=1}^{M} \max(\kappa - s_{k,m}, 0).
 \end{aligned}
 \label{eq:loss_bit}
\end{equation}
This objective penalizes a bit when its signed logit remains below a prescribed margin through the feed-forward 3DGS rendering pipeline, where $\lambda$ weights the loss and $\kappa$ specifies the confidence margin. A bit contributes no margin penalty once $s_{k,m}$ reaches $\kappa$. The loss therefore focuses optimization on insufficiently confident bits and avoids further pressure on bits that already satisfy the target margin, supporting watermark recovery with less unnecessary distortion.

\subsubsection{Stealth-Preserving Optimization.}
The successful decoding alone does not guarantee that an attack is visually inconspicuous. We therefore constrain the attacked novel views to remain close to the clean renderings while carrying the target message. To preserve original scene appearance, we develop a stealth-preserving rendering loss, penalizing image-level and frequency-level discrepancies between attacked renderings $Y_k^{adv}$ and clean renderings $Y_k$ of the same target novel view. The loss is defined as:
\begin{equation}
 \begin{aligned}
  \mathcal{L}_{sp} = \frac{1}{K} \sum_{k=1}^K (||Y_k^{adv} - Y_k||_1 + \left\|
\phi\!\left(Y_k^{adv}\right)
-
\phi\!\left(Y_k\right)
\right\|_{1}),
 \end{aligned}
 \label{eq:loss_benign}
\end{equation}
where $\phi$ denotes a low-pass operator implemented using average pooling. The first term penalizes pixel-space deviations, whereas the second preserves low-frequency scene structure. This render-space objective is important because small input perturbations can be amplified by Gaussian prediction and rendering. Unlike $\mathcal{L}_{\ell_2}$, which constrains the context perturbations, $\mathcal{L}_{sp}$ directly limits changes in the final novel views.

\subsubsection{Overall Optimization.}
Based on proposed components, we optimize test-time perturbations on the context views such that a frozen feed-forward 3DGS model renders consistent invisible watermarks while preserving visual fidelity. \Cref{alg:opt} describes two attack variants and instantiates the overall objective $\mathcal{L}$ in~(\ref{eq:attack_definition}), where $\mathcal{L}_{\ell_2}$ limits perturbation energy, $\mathcal{L}_{bit}$ enforces recovery of the target message, and $\mathcal{L}_{sp}$ preserves rendering fidelity. The \textbf{\emph{Stealthy Attack}} additionally uses $\mathcal{L}_{margin}$ to stop increasing the confidence of bits that already satisfy the prescribed margin. 


\section{Experiments}

\subsection{Experimental Settings}

\noindent\textbf{Datasets, Evaluation Metrics, and Configurations.} We evaluate on two large-scale datasets: RealEstate10K~\cite{zhou2018stereo} and ACID~\cite{liu2021infinite}, measuring Bit Accuracy (Bit Acc), PSNR, SSIM, and LPIPS. We use the pretrained $48$-bit message extractor from Stable Signature~\cite{fernandez2023stable}. We conduct experiments on pretrained feed-forward 3DGS models: MVSplat~\cite{chen2024mvsplat} and IDESplat~\cite{long2026idesplat}. The 3DGS models remain frozen in all settings, evaluating perturbation budgets $\epsilon$ of $8/255$, $2/255$, and $1/255$. We compare three test-time configurations: (i) \emph{No Attack}, which renders from clean context views without perturbation; (ii) \emph{Basic Attack}, which directly optimizes bounded context perturbations; and (iii) \emph{Stealthy Attack}, which combines the advanced perturbation parameterization with margin-based learning.

\noindent\textbf{Implementations.} The model receives two context views and renders three target novel views for each scene. The \emph{Basic Attack} runs for $70$ steps, and the \emph{Stealthy Attack} runs for $50$ steps with a learning rate of $0.01$. The length $M$ of target binary message is $48$. We set $\lambda$ to $30$ for stealth learning, and the perturbation weight $\lambda_{\ell_2}$ is $10^{-4}$ by following common practice. The confidence margin $\kappa$ is set to $0$, and the rendering loss uses average pooling with a kernel size of $8$.

\subsection{Main Results}

\noindent\textbf{Bit Accuracy and Rendering Quality.}
The main results evaluate whether the attacks can inject the target watermark without substantially degrading novel-view quality. \Cref{tab:main_re10k} and~\Cref{tab:main_ACID} report this trade-off on RealEstate10K and ACID, respectively. Both attack variants achieve high bit accuracy on MVSplat and IDESplat. We report results on various attack strengths $\epsilon$. Reducing $\epsilon$ from $8/255$ to $1/255$ makes the watermark process more difficult and slightly lowers bit accuracy, yet the \emph{Stealthy Attack} continues to retain high decoding performance and rendering fidelity. At $\epsilon=8/255$, the \emph{Stealthy Attack} achieves successful watermark decoding performance, and at $\epsilon=1/255$ the \emph{Stealthy Attack} keeps rendering quality close to the \emph{No Attack} values. At the same budget $\epsilon$, the \emph{Stealthy Attack} consistently preserves more of the clean rendering quality than the \emph{Basic Attack}. 

\begin{figure}[t]
\centering
\includegraphics[width=1.0\columnwidth]{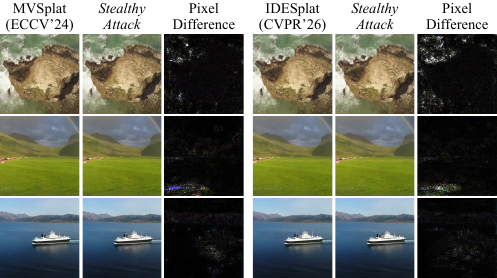}
\caption{Qualitative results of the proposed \textit{Stealthy Attack} on the ACID dataset with residual $\times 10$ as pixel difference.}
\label{fig:vis_acid}
\end{figure}
\begin{figure}[t]
\centering
\includegraphics[width=1.0\columnwidth]{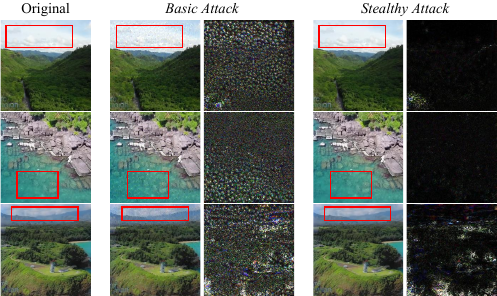}
\caption{Visual comparisons on the ACID dataset using IDESplat with attack strength $\epsilon=\frac{8}{255}$.}
\label{fig:vis_acid_basic}
\end{figure}
\begin{figure*}[t]
\centering
\includegraphics[width=1.0\linewidth]{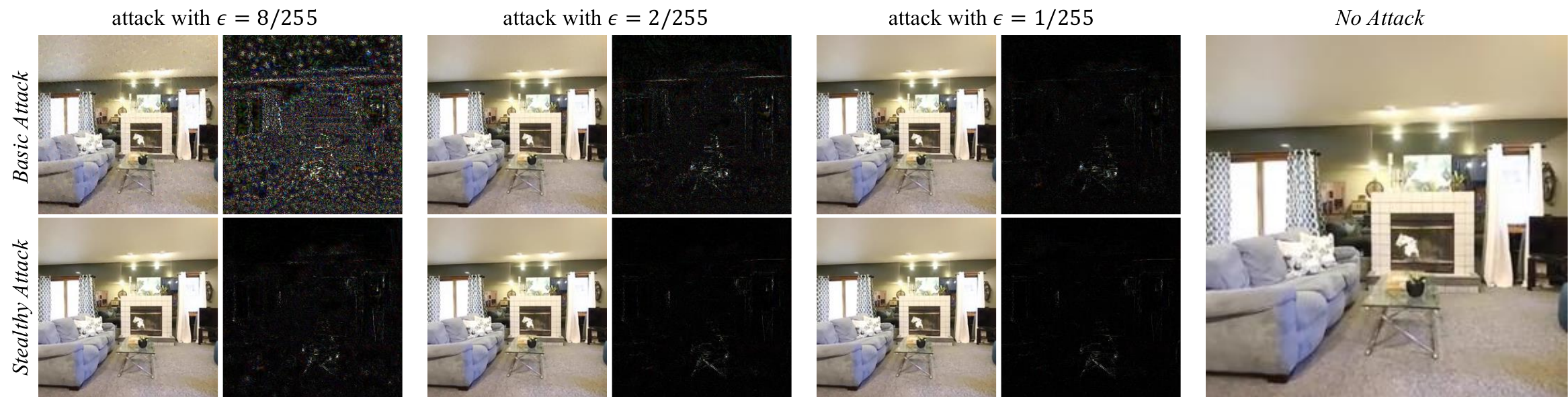}
\caption{Visual comparison between the \emph{Basic Attack} and \emph{Stealthy Attack} on the RealEstate10K dataset using IDESplat under different attack strengths. For each perturbation budget $\epsilon = 8/255, 2/255, 1/255$, we show the attacked rendering together with its residual map, while the rightmost column presents the clean rendering without attack.}
\label{fig:vis_re10k}
\end{figure*}

\noindent\textbf{Qualitative Visualization.}
We visualize attack results on RealEstate10K and ACID datasets. \Cref{fig:vis_acid} compares clean and attacked renderings from MVSplat and IDESplat on ACID using the \textit{Stealthy Attack} with $\epsilon=8/255$. The attacked renderings remain visually close to the clean outputs, while the pixel-wise residuals reveal weak changes rather than large structural distortions. This behavior is consistent across both 3DGS models, demonstrating the strong imperceptibility of our attack. \Cref{fig:vis_acid_basic} directly compares the two attack variants. The \emph{Basic Attack} produces noticeable speckled artifacts, particularly in smooth regions such as sky, water, and distant backgrounds. The red boxes identify representative local distortions. In comparison, the \emph{Stealthy Attack} produces cleaner local regions that remain much closer to the original generations with fewer visible residuals. In addition, \Cref{fig:vis_re10k} shows the same pattern on RealEstate10K across perturbation budgets from $\epsilon=8/255$ to $1/255$. Both attacks become less visually intrusive as the budget decreases, but the \emph{Basic Attack} retains stronger residual responses. 


\begin{table}[t]
\centering
\small
\setlength{\tabcolsep}{1.8pt}
\renewcommand{\arraystretch}{1.0}
\begin{tabular}{l|c|c|c|c|c}
\toprule
 \begin{tabular}[l]{@{}l@{}}\emph{\textbf{Stealthy}}\\  \emph{\textbf{Attack} (ours)}\end{tabular} & \begin{tabular}[c]{@{}c@{}}No\\  Distortion\end{tabular} & \begin{tabular}[c]{@{}c@{}}Noise\\ $\mu=0.1$\end{tabular} & \begin{tabular}[c]{@{}c@{}}Scaling\\ $75\%$\end{tabular} & \begin{tabular}[c]{@{}c@{}}Blur\\ $\sigma=0.1$\end{tabular} & \begin{tabular}[c]{@{}c@{}}Brightness\\ 0.5 $\sim$ 1.5\end{tabular} \\
\midrule

RealEstate10K 
& 99.87 & 93.79 & 81.08 & 98.74 & 90.78 \\

 ACID
& 99.89 & 94.39 & 80.67 & 97.89 & 91.42 \\

\bottomrule
\end{tabular}
\caption{Robustness of the \emph{Stealthy Attack} to image distortions. We report bit accuracy on IDESplat~\cite{long2026idesplat} for the RealEstate10K and ACID datasets.}
\label{tab:image_distortion}
\end{table}

\begin{table}[t]
\centering
\small
\setlength{\tabcolsep}{2.0pt}
\renewcommand{\arraystretch}{1.0}
   \begin{tabular}{l|ccc|ll}
   \toprule
   Target Settings & \multicolumn{3}{c|}{Rendering Quality} &  \multicolumn{2}{c}{\textbf{OD} and \textbf{OA}} \\
   \midrule
  Generalized views & PSNR $\uparrow$ & SSIM $\uparrow$ & LPIPS $\downarrow$ & \multicolumn{2}{c}{Bit Acc $\uparrow$} \\
   \midrule
   $\{84, 102, 129\}$ & 28.37 & 0.924 & 0.094 & 100.0$_{\text{\tiny{\textcolor{black}{\emph{seen}}}}}$ & 100.0   \\
   $\{94, 112, 139\}$ & 24.82 & 0.894 & 0.105 & 98.61$_{\text{\tiny{\textcolor{black}{\emph{nearby}}}}}$ &  98.61  \\
   $\{64, 82, 109\}$ & 25.90 & 0.906 & 0.104 & 97.92$_{\text{\tiny{\textcolor{black}{\emph{nearby}}}}}$ &  99.31  \\
   $\{44, 62, 89\}$ & 22.24 & 0.867 & 0.156 & 97.22$_{\text{\tiny{\textcolor{black}{\emph{faraway}}}}}$ & 98.61   \\
   $\{24, 42, 69\}$ & 15.55 & 0.752 & 0.274 & 94.44$_{\text{\tiny{\textcolor{black}{\emph{faraway}}}}}$ &  99.31 \\
   \midrule 
   \multicolumn{6}{l}{\textbf{O}ptimized views: \textbf{D}efault setting is $\{84, 102, 129\} \Rightarrow $ \textbf{OD}} \\
   \multicolumn{6}{l}{\textbf{O}ptimized views: \textbf{A}mplified setting is $\{24, 82, 139\} \Rightarrow $ \textbf{OA}} \\
   \bottomrule
   \end{tabular}
\caption{Cross-view generalization on the RealEstate10K dataset. We report bit accuracy and rendering quality on MVSplat under \emph{Stealthy Attack} with $\epsilon$ as $8/255$. We provide generalized views, with settings of optimized views, containing the default setting (OD) and the amplified setting (OA).}
\label{tab:cross_view}
\end{table}

\noindent\textbf{Robustness for Image Distortion.}
We evaluate the robustness of common distortions, applying additive noise, scaling, blur, and brightness adjustment to the rendered images. \Cref{tab:image_distortion} reports the resulting bit accuracy, retaining high bit accuracy under additive noise, blur, and brightness changes on both RealEstate10K and ACID. Scaling produces the largest decrease, suggesting as the most challenging evaluated distortion. Nevertheless, the watermark remains stable under the practical transformations, showing that the attack is not limited to unmodified renderings.

\noindent\textbf{Robustness for Cross-View Generalization.}
We further evaluate whether the optimized watermark is restricted to the target views used during the attack, such that the watermark generalizes to previously unseen views. Following the definition in the Methodology, we evaluate the cross-view generalization by comparing three settings: \emph{seen views}, which are used during attack optimization, \emph{nearby unseen views}, which are unused views locally sampled around seen cameras, and \emph{faraway unseen views}, which are sampled from distant views. For unseen views, we keep the two attacked context views fixed and render previously unused target cameras from the same scene using the frozen MVSplat model. \Cref{tab:cross_view} shows that the target message remains highly decodable on nearby unseen views, whereas larger viewpoint shifts reduce bit accuracy. The amplified optimization setting further improves bit accuracy on the evaluated unseen views. Overall, the watermark exhibits view consistency rather than merely being overfitted to a fixed set of target views.

\noindent\textbf{Robustness for Cross-Model Generalization.}
We evaluate whether the optimized perturbations transfer between feed-forward 3DGS architectures. Specifically, we optimize the adversarial context views on a source model and pass them unchanged to a target model. The transfer requires no additional training, perturbation updates, loss optimization, or model modification. \Cref{tab:cross_model} reports bit accuracy of $93.65\%$ and $93.41\%$ on ACID, with PSNR values of $28.12$ and $28.97$. These results demonstrate that the attack is not confined to the source architecture and can persist across different feed-forward 3DGS pipelines, exhibiting promising robustness under cross-model generalization. We provide related visualizations in the supplementary materials.

\begin{table}[t]
\centering
\small
\setlength{\tabcolsep}{3.4pt}
\renewcommand{\arraystretch}{1.1}
   \begin{tabular}{l|cccc}
   \toprule
  Generalized models & PSNR $\uparrow$ & SSIM $\uparrow$ & LPIPS $\downarrow$ & Bit Acc $\uparrow$ \\
   \midrule
   IDESplat $\rightarrow$ MVSplat & 28.12 & 0.839 & 0.156 & 93.65   \\
   MVSplat $\rightarrow$ IDESplat  & 28.97 &0.856 & 0.138 & 93.41\\
   \bottomrule
   \end{tabular}
\caption{Cross-model generalization between IDESplat and MVSplat over ACID scenes. Perturbations are optimized on the source model and evaluated unchanged on target model.}
\label{tab:cross_model}
\end{table}

\subsection{Ablation Study}

To evaluate the effect of different modules, we conduct ablations on the RealEstate10K dataset, with the \emph{Stealthy Attack} of $8/255$ attack budget on MVSplat. 

\noindent\textbf{Effectiveness of Objective Combination.}
\Cref{tab:ablation_objective} shows different combinations of the objective components. Using only $\mathcal{L}_{\ell_2}$ and $\mathcal{L}_{bit}$ achieves $97.92\%$ bit accuracy but reduces PSNR to $24.56$, showing that input regularization alone does not preserve rendering fidelity. Conversely, combining $\mathcal{L}_{\ell_2}$ and $\mathcal{L}_{sp}$ without a watermark objective yields clean-level rendering quality but only $45.83\%$ bit accuracy. Adding $\mathcal{L}_{sp}$ improves the watermark–fidelity balance. Using $\mathcal{L}_{\ell_2}$ and $\mathcal{L}_{margin}$ restores decoding performance and significantly improves fidelity, confirming the effectiveness of the margin-based learning. The complete objective retains high bit accuracy and provides the best overall rendering-quality balance. These results show that the proposed objectives are complementary: $\mathcal{L}_{bit}$ and $\mathcal{L}_{margin}$ support reliable message recovery, whereas $\mathcal{L}_{sp}$ and $\mathcal{L}_{\ell_2}$ constrain visual distortion to preserve visual fidelity and imperceptibility.


\begin{table}[t]
\centering
\small
\setlength{\tabcolsep}{2.2pt}
\renewcommand{\arraystretch}{1.1}
   \begin{tabular}{cccc|cccc}
        \toprule
        $\mathcal{L}_{\ell_2}$ & $\mathcal{L}_{bit}$ & $\mathcal{L}_{sp}$ & $\mathcal{L}_{margin}$& Bit Acc $\uparrow$ & PSNR $\uparrow$ & SSIM $\uparrow$ & LPIPS $\downarrow$ \\
        \midrule
       \checkmark & \checkmark & \usym{2613} & \usym{2613} & 97.92 & 24.56 & 0.821 & 0.238 \\
       \checkmark & \usym{2613} & \checkmark & \usym{2613} & 45.83 & 26.36 & 0.868 & 0.129 \\
       \checkmark & \checkmark & \checkmark & \usym{2613} & 97.92 &  25.86 & 0.845 & 0.193 \\
       \checkmark & \usym{2613} & \usym{2613} & \checkmark & 99.91 & 26.11 & 0.863 & 0.143 \\
       \checkmark & \checkmark & \checkmark & \checkmark & 99.91 & 26.29 & 0.865 & 0.136 \\
        \bottomrule
    \end{tabular}
\caption{Ablation on different design combinations of the objective components on the \emph{Stealthy Attack}.}
\label{tab:ablation_objective}
\end{table}

\begin{figure}[t]
\centering
\includegraphics[width=1.0\columnwidth]{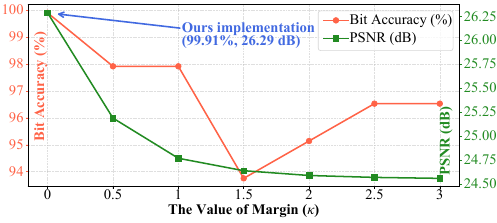}
\caption{Ablation on the bit-level margin $\kappa$ of \emph{Stealthy Attack}. The left and right y-axes report Bit Accuracy and PSNR, with the blue arrow indicating our selected setting.}
\label{fig:kappa}
\end{figure}

\noindent\textbf{Effectiveness of the Margin.} 
We evaluate whether requiring larger margins improves watermark recovery by varying the bit-level margin $\kappa$ from $0$ to $3$. As shown in~\Cref{fig:kappa}, $\kappa=0$ achieves the best observed trade-off, with bit accuracy of $99.91$ and PSNR of $26.29$. Increasing $\kappa$ lowers bit accuracy and consistently degrades rendering quality. Larger margins therefore impose additional optimization pressure without improving decoding in this setting. We use $\kappa=0$ for the final \emph{Stealthy Attack}, for which placing each bit on the correct side of the decision boundary is sufficient.

\section{Conclusion}

We present a test-time invisible watermark against pretrained feed-forward 3DGS. The attack induces frozen models to render novel views carrying a target hidden message while maintaining visual fidelity. Experiments on attacks and generalizations demonstrate accuracy and robustness, revealing a previously overlooked attacker-side risk in deployed feed-forward 3DGS systems. We hope this work motivates future research on stronger defenses against watermark misuse.


\section{Acknowledgments}
This research is supported by the National Natural Science Foundation of China under Grant No. 62601328.


\bibliography{aaai2027}

@article{zhou2018stereo,
  title={Stereo magnification: Learning view synthesis using multiplane images},
  author={Zhou, Tinghui and Tucker, Richard and Flynn, John and Fyffe, Graham and Snavely, Noah},
  journal={TOG},
  pages={65},
  year={2018}
}

@inproceedings{liu2021infinite,
  title={Infinite nature: Perpetual view generation of natural scenes from a single image},
  author={Liu, Andrew and Tucker, Richard and Jampani, Varun and Makadia, Ameesh and Snavely, Noah and Kanazawa, Angjoo},
  booktitle={ICCV},
  year={2021}
}

@inproceedings{chen2024mvsplat,
  title={Mvsplat: Efficient 3d gaussian splatting from sparse multi-view images},
  author={Chen, Yuedong and Xu, Haofei and Zheng, Chuanxia and Zhuang, Bohan and Pollefeys, Marc and Geiger, Andreas and Cham, Tat-Jen and Cai, Jianfei},
  booktitle={ECCV},
  year={2024}
}

@inproceedings{long2026idesplat,
  title={IDESplat: Iterative Depth Probability Estimation for Generalizable 3D Gaussian Splatting},
  author={Long, Wei and Wu, Haifeng and Jiang, Shiyin and Zhang, Jinhua and Ji, Xinchun and Gu, Shuhang},
  booktitle={CVPR},
  year={2026}
}

@inproceedings{fernandez2023stable,
  title={The stable signature: Rooting watermarks in latent diffusion models},
  author={Fernandez, Pierre and Couairon, Guillaume and J{\'e}gou, Herv{\'e} and Douze, Matthijs and Furon, Teddy},
  booktitle={ICCV},
  year={2023}
}

@article{kerbl20233d,
  title={3d gaussian splatting for real-time radiance field rendering.},
  author={Kerbl, Bernhard and Kopanas, Georgios and Leimk{\"u}hler, Thomas and Drettakis, George},
  journal={TOG},
  volume={42},
  number={4},
  pages={139--1},
  year={2023}
}

@inproceedings{charatan2024pixelsplat,
  title={pixelsplat: 3d gaussian splats from image pairs for scalable generalizable 3d reconstruction},
  author={Charatan, David and Li, Sizhe Lester and Tagliasacchi, Andrea and Sitzmann, Vincent},
  booktitle={CVPR},
  year={2024}
}

@inproceedings{xu2025depthsplat,
  title={Depthsplat: Connecting gaussian splatting and depth},
  author={Xu, Haofei and Peng, Songyou and Wang, Fangjinhua and Blum, Hermann and Barath, Daniel and Geiger, Andreas and Pollefeys, Marc},
  booktitle={CVPR},
  year={2025}
}

@inproceedings{lu2025poison,
  title={Poison-splat: Computation cost attack on 3d gaussian splatting},
  author={Lu, Jiahao and Zhang, Yifan and Shen, Qiuhong and Wang, Xinchao and Yan, Shuicheng},
  booktitle={ICLR},
  year={2025}
}

@inproceedings{ke2025stealthattack,
  title={StealthAttack: Robust 3D Gaussian Splatting Poisoning via Density-Guided Illusions},
  author={Ke, Bo-Hsu and Xie, You-Zhe and Liu, Yu-Lun and Chiu, Wei-Chen},
  booktitle={ICCV},
  year={2025}
}

@inproceedings{chen2025guardsplat,
  title={GuardSplat: efficient and robust watermarking for 3d gaussian splatting},
  author={Chen, Zixuan and Wang, Guangcong and Zhu, Jiahao and Lai, Jianhuang and Xie, Xiaohua},
  booktitle={CVPR},
  year={2025}
}

@inproceedings{jang20253d,
  title={3d-gsw: 3d gaussian splatting for robust watermarking},
  author={Jang, Youngdong and Park, Hyunje and Yang, Feng and Ko, Heeju and Choo, Euijin and Kim, Sangpil},
  booktitle={CVPR},
  year={2025}
}

@inproceedings{li2026write,
  title={Write Where It Matters: Policy-Guided Watermarks for 3D Gaussian Splatting},
  author={Li, Nan and Zeng, Yike and Zhang, Qian and Zhang, Qi and Pan, Zhiyi and Feng, Wei and Wan, Liang},
  booktitle={CVPR},
  year={2026}
}

@article{tan2024watergs,
  title   = {WATER-GS: Toward Copyright Protection for 3D Gaussian Splatting via Universal Watermarking},
  author  = {Tan, Yuqi and Liu, Xiang and Xie, Shuzhao and Chen, Bin and Xia, Shu-Tao and Wang, Zhi},
  journal = {arXiv preprint arXiv:2412.05695},
  year    = {2024}
}

@article{huang2024gaussianmarker,
  title   = {GaussianMarker: Uncertainty-Aware Copyright Protection of 3D Gaussian Splatting},
  author  = {Huang, Xiufeng and Li, Ruiqi and Cheung, Yiu-ming and Cheung, Ka Chun and See, Simon and Wan, Renjie},
  journal = {arXiv preprint arXiv:2410.23718},
  year    = {2024}
}

@article{li2025gsmarker,
  title   = {GS-Marker: Generalizable and Robust Watermarking for 3D Gaussian Splatting},
  author  = {Li, Lijiang and Wang, Jinglu and Ming, Xiang and Lu, Yan},
  journal = {arXiv preprint arXiv:2503.18718},
  year    = {2025}
}

@article{huang2025marksplatter,
  title   = {MarkSplatter: Generalizable Watermarking for 3D Gaussian Splatting Model via Splatter Image Structure},
  author  = {Huang, Xiufeng and Luo, Ziyuan and Song, Qi and Wang, Ruofei and Wan, Renjie},
  journal = {arXiv preprint arXiv:2509.00757},
  year    = {2025}
}

@article{jiang2025anysplat,
  title={Anysplat: Feed-forward 3d gaussian splatting from unconstrained views},
  author={Jiang, Lihan and Mao, Yucheng and Xu, Linning and Lu, Tao and Ren, Kerui and Jin, Yichen and Xu, Xudong and Yu, Mulin and Pang, Jiangmiao and Zhao, Feng and others},
  journal={TOG},
  volume={44},
  number={6},
  pages={1--16},
  year={2025}
}

@inproceedings{huang2025no,
  title={No pose at all: Self-supervised pose-free 3d gaussian splatting from sparse views},
  author={Huang, Ranran and Mikolajczyk, Krystian},
  booktitle={ICCV},
  year={2025}
}

@inproceedings{chen2026towards,
  title={Towards Memory-Based Temporal Coherence in Pose-Free 3D Gaussian Splatting},
  author={Chen, Yang and Shen, Shuai and Duan, Yueqi and Tan, Yap-Peng},
  booktitle={ICASSP},
  year={2026}
}

@inproceedings{liu2025learning,
  title={Learning Efficient and Generalizable Human Representation with Human Gaussian Model},
  author={Liu, Yifan and Zhang, Shengjun and Dai, Chensheng and Chen, Yang and Liu, Hao and Li, Chen and Duan, Yueqi},
  booktitle={ICCV},
  year={2025}
}

@article{cheng2025x,
  title={X-SG2S: Safe and Generalizable Gaussian Splatting with X-dimensional Watermarks},
  author={Cheng, Zihang and Zhuang, Huiping and Li, Chun and Meng, Xin and Li, Ming and Yu, Fei Richard and Nie, Liqiang},
  journal={arXiv preprint arXiv:2502.10475},
  year={2025}
}

@article{li2024gaussianstego,
  title={Gaussianstego: A generalizable stenography pipeline for generative 3d gaussians splatting},
  author={Li, Chenxin and Liu, Hengyu and Fan, Zhiwen and Li, Wuyang and Liu, Yifan and Pan, Panwang and Yuan, Yixuan},
  journal={arXiv preprint arXiv:2407.01301},
  year={2024}
}

@article{zhang2025securegs,
  title={Securegs: Boosting the security and fidelity of 3d gaussian splatting steganography},
  author={Zhang, Xuanyu and Meng, Jiarui and Xu, Zhipei and Yang, Shuzhou and Wu, Yanmin and Wang, Ronggang and Zhang, Jian},
  journal={arXiv preprint arXiv:2503.06118},
  year={2025}
}

@inproceedings{jiang2025secure3dgs,
  title={Secure3DGS: A Robust and Imperceptible Digital Watermarking Framework for 3D Gaussian Splatting},
  author={Jiang, Yanfeng and Ji, Naye},
  booktitle={CVIP},
  year={2025}
}

@inproceedings{hu2026se3dgsmark,
  title={Se3DGSMark: Securing Frequency-Based Watermarking with Token Chunking for 3DGS},
  author={Hu, Kun and Zhang, Yibo and Wang, Xiaochao and Zou, Hong and Wang, Xingjun},
  booktitle={ICASSP},
  year={2026}
}

@article{hong2025gausstrap,
  title={GaussTrap: Stealthy Poisoning Attacks on 3D Gaussian Splatting for Targeted Scene Confusion},
  author={Hong, Jiaxin and Chen, Sixu and Sun, Shuoyang and Yu, Hongyao and Fang, Hao and Tan, Yuqi and Chen, Bin and Qi, Shuhan and Li, Jiawei},
  journal={arXiv preprint arXiv:2504.20829},
  year={2025}
}

@article{chen2026spectral,
  title={Spectral Defense Against Resource-Targeting Attack in 3D Gaussian Splatting},
  author={Chen, Yang and Yu, Yi and He, Jiaming and Duan, Yueqi and Zhu, Zheng and Tan, Yap-Peng},
  journal={arXiv preprint arXiv:2603.12796},
  year={2026}
}

@inproceedings{panda2025adversarial,
  title={Adversarial Machine Learning: Analyzing Carlini \& Wagner Attacks},
  author={Panda, Sibaram Prasad},
  booktitle={ICIMIA},
  year={2025}
}

@inproceedings{lu2024scaffold,
  title={Scaffold-gs: Structured 3d gaussians for view-adaptive rendering},
  author={Lu, Tao and Yu, Mulin and Xu, Linning and Xiangli, Yuanbo and Wang, Limin and Lin, Dahua and Dai, Bo},
  booktitle={CVPR},
  year={2024}
}

@inproceedings{chen2025dashgaussian,
  title={Dashgaussian: Optimizing 3d gaussian splatting in 200 seconds},
  author={Chen, Youyu and Jiang, Junjun and Jiang, Kui and Tang, Xiao and Li, Zhihao and Liu, Xianming and Nie, Yinyu},
  booktitle={CVPR},
  year={2025}
}

@inproceedings{ren2026fastgs,
  title={Fastgs: Training 3d gaussian splatting in 100 seconds},
  author={Ren, Shiwei and Wen, Tianci and Fang, Yongchun and Lu, Biao},
  booktitle={CVPR},
  year={2026}
}

@inproceedings{yu2024mip,
  title={Mip-splatting: Alias-free 3d gaussian splatting},
  author={Yu, Zehao and Chen, Anpei and Huang, Binbin and Sattler, Torsten and Geiger, Andreas},
  booktitle={CVPR},
  year={2024}
}

@inproceedings{liu2025monosplat,
  title={MonoSplat: Generalizable 3D Gaussian Splatting from Monocular Depth Foundation Models},
  author={Liu, Yifan and Fan, Keyu and Yu, Weihao and Li, Chenxin and Lu, Hao and Yuan, Yixuan},
  booktitle={CVPR},
  year={2025}
}

@inproceedings{kang2025selfsplat,
  title={SelfSplat: Pose-Free and 3D Prior-Free Generalizable 3D Gaussian Splatting},
  author={Kang, Gyeongjin and Yoo, Jisang and Park, Jihyeon and Nam, Seungtae and Im, Hyeonsoo and Shin, Sangheon and Kim, Sangpil and Park, Eunbyung},
  booktitle={CVPR},
  year={2025}
}

@inproceedings{zhang2025flare,
  title={FLARE: Feed-forward Geometry, Appearance and Camera Estimation from Uncalibrated Sparse Views},
  author={Zhang, Shangzhan and Wang, Jianyuan and Xu, Yinghao and Xue, Nan and Rupprecht, Christian and Zhou, Xiaowei and Shen, Yujun and Wetzstein, Gordon},
  booktitle={CVPR},
  year={2025}
}

@inproceedings{zhang2026sparsesplat,
  title={SparseSplat: Towards Applicable Feed-Forward 3D Gaussian Splatting with Pixel-Unaligned Prediction},
  author={Zhang, Zicheng and Meng, Xiangting and Wu, Ke and Ding, Wenchao},
  booktitle={CVPR},
  year={2026}
}

@inproceedings{zhang2026anchorsplat,
  title={AnchorSplat: Feed-Forward 3D Gaussian Splatting with 3D Geometric Priors},
  author={Zhang, Xiaoxue and Zheng, Xiaoxu and Yin, Yixuan and Zhao, Tiao and Tang, Kaihua and Mi, Michael Bi and Xu, Zhan and Chen, Dave Zhenyu},
  booktitle={CVPR},
  year={2026}
}

@article{jeong2026viewsplat,
  title={ViewSplat: View-Adaptive Dynamic Gaussian Splatting for Feed-Forward Synthesis},
  author={Jeong, Moonyeon and Min, Seunggi and Lee, Suhyeon and Seong, Hongje},
  journal={arXiv preprint arXiv:2603.25265},
  year={2026}
}

@inproceedings{chen2026gifsplat,
  title={Gifsplat: Generative prior-guided iterative feed-forward 3d gaussian splatting from sparse views},
  author={Chen, Tianyu and Xiang, Wei and Han, Kang and Lu, Yu and Wu, Di and Liu, Gaowen and Kompella, Ramana Rao},
  booktitle={CVPR},
  year={2026}
}

@inproceedings{li2026tokensplat,
  title={Tokensplat: Token-aligned 3d gaussian splatting for feed-forward pose-free reconstruction},
  author={Li, Yihui and Lv, Chengxin and Tang, Zichen and Yang, Hongyu and Huang, Di},
  booktitle={CVPR},
  year={2026}
}

@inproceedings{ye2025no,
  title={No pose, no problem: Surprisingly simple 3d gaussian splats from sparse unposed images},
  author={Ye, Botao and Liu, Sifei and Xu, Haofei and Li, Xueting and Pollefeys, Marc and Yang, Ming-Hsuan and Peng, Songyou},
  booktitle={ICLR},
  year={2025}
}

@article{ye2025yonosplat,
  title={YoNoSplat: You Only Need One Model for Feedforward 3D Gaussian Splatting},
  author={Ye, Botao and Chen, Boqi and Xu, Haofei and Barath, Daniel and Pollefeys, Marc},
  journal={arXiv preprint arXiv:2511.07321},
  year={2025}
}

@inproceedings{lou20253d,
  title={3d gaussian splatting driven multi-view robust physical adversarial camouflage generation},
  author={Lou, Tianrui and Jia, Xiaojun and Liang, Siyuan and Liang, Jiawei and Zhang, Ming and Xiao, Yanjun and Cao, Xiaochun},
  booktitle={ICCV},
  year={2025}
}

@inproceedings{zeng2026fading,
  title={Fading the digital ink: A universal black-box attack framework for 3dgs watermarking systems},
  author={Zeng, Qingyuan and Jiang, Shu and Lin, Jiajing and Wang, Zhenzhong and Tan, Kay Chen and Jiang, Min},
  booktitle={AAAI},
  year={2026}
}

@article{meng2025gaussian,
  title={Gaussian splitting attack: Gaussian splatting-based multi-view 3D adversarial attack},
  author={Meng, Lingzhuang and Shao, Mingwen and Qiao, Yuanjian and Liu, Wenjie and Lv, Xiang},
  journal={PR},
  pages={112466},
  year={2025}
}

@inproceedings{carlini2017towards,
  author    = {Nicholas Carlini and David Wagner},
  title     = {Towards Evaluating the Robustness of Neural Networks},
  booktitle = {IEEE S\&P},
  year      = {2017}
}

@article{chen2026pointvdp,
  title={PointVDP: Learning view-dependent projection by fireworks rays for 3D point cloud segmentation},
  author={Chen, Yang and Duan, Yueqi and Sun, Haowen and Wang, Ziwei and Lu, Jiwen and Tan, Yap-Peng},
  journal={PR},
  volume={177},
  pages={113313},
  year={2026}
}

@inproceedings{chen2024adaptive,
  title={Adaptive margin contrastive learning for ambiguity-aware 3d semantic segmentation},
  author={Chen, Yang and Duan, Yueqi and Zhang, Runzhong and Tan, Yap-Peng},
  booktitle={ICME},
  year={2024}
}

@article{chen2025ambiguity,
  title={Ambiguity-aware point cloud segmentation by adaptive margin contrastive learning},
  author={Chen, Yang and Duan, Yueqi and Sun, Haowen and Lu, Jiwen and Tan, Yap-Peng},
  journal={IEEE TMM},
  year={2025}
}

@inproceedings{ong2023quad, 
title={Quad-tier entity fusion contrastive representation learning for knowledge aware recommendation system}, 
author={Ong, Rongqing Kenneth and Qiu, Wei and Khong, Andy WH}, booktitle={ACM CIKM}, 
pages={1949--1959}, 
year={2023} }

@article{guo2026solo,
  title={SOLO: Towards Sample-Faithful and Detectable LLM Watermarking under Repeated Sampling via Content-Anchored Single-Owner Contexts},
  author={Guo, Zhongliang and Lin, Yan and Qian, Yifei and Zhao, Shuai and Xiao, Luwei and Liu, Daizong and Lau, Chun Pong},
  journal={arXiv preprint arXiv:2611.34190},
  year={2026}
}

@inproceedings{he2026tear,
  title={TEAR: Temporal-aware Automated Red-teaming for Text-to-Video Models},
  author={He, Jiaming and Hou, Guanyu and Li, Hongwei and Huang, Zhicong and Chen, Kangjie and Yu, Yi and Jiang, Wenbo and Xu, Guowen and Zhang, Tianwei},
  booktitle={CVPR},
  year={2026}
}

@inproceedings{yu2026spikeretiming,
  title={Time Is All It Takes: Spike-Retiming Attacks on Event-Driven Spiking Neural Networks},
  author={Yu, Yi and Zhang, Qixin and Ye, Shuhan and Lin, Xun and Wei, Qianshan and Wang, Kun and Yang, Wenhan and Tao, Dacheng and Jiang, Xudong},
  booktitle={ICLR},
  year={2026}
}

@inproceedings{yu2025mtl,
  title={MTL-UE: Learning to Learn Nothing for Multi-Task Learning},
  author={Yu, Yi and Xia, Song and YANG, SIYUAN and Kong, Chenqi and Yang, Wenhan and Lu, Shijian and Tan, Yap-Peng and Kot, Alex},
  booktitle={ICML},
  year={2025}
}

@article{yu2025towards,
  title={Towards Model Resistant to Transferable Adversarial Examples via Trigger Activation},
  author={Yu, Yi and Xia, Song and Lin, Xun and Kong, Chenqi and Yang, Wenhan and Lu, Shijian and Tan, Yap-Peng and Kot, Alex C},
  journal={IEEE TIFS},
  year={2025}
}

@inproceedings{yu2025backdoor,
  title={Backdoor attacks against no-reference image quality assessment models via a scalable trigger},
  author={Yu, Yi and Xia, Song and Lin, Xun and Yang, Wenhan and Lu, Shijian and Tan, Yap-Peng and Kot, Alex},
  booktitle={AAAI},
  year={2025}
}

@article{yu2025robust,
  title={Robust and Transferable Backdoor Attacks Against Deep Image Compression With Selective Frequency Prior},
  author={Yu, Yi and Wang, Yufei and Yang, Wenhan and Guo, Lanqing and Lu, Shijian and Duan, Ling-Yu and Tan, Yap-Peng and Kot, Alex C},
  journal={IEEE TPAMI},
  year={2025}
}

@inproceedings{wu2025temporal,
  title={Temporal Unlearnable Examples: Preventing Personal Video Data from Unauthorized Exploitation by Object Tracking},
  author={Wu, Qiangqiang and Yu, Yi and Kong, Chenqi and Liu, Ziquan and Wan, Jia and Li, Haoliang and Kot, Alex C and Chan, Antoni B},
  booktitle={ICCV},
  year={2025}
}

@inproceedings{yu2024purify,
  title={Purify Unlearnable Examples via Rate-Constrained Variational Autoencoders},
  author={Yu, Yi and Wang, Yufei and Xia, Song and Yang, Wenhan and Lu, Shijian and Tan, Yap-Peng and Kot, Alex},
  booktitle={ICML},
  year={2024}
}

@inproceedings{xia2024mitigating,
  title={Mitigating the Curse of Dimensionality for Certified Robustness via Dual Randomized Smoothing},
  author={Xia, Song and Yu, Yi and Jiang, Xudong and Ding, Henghui},
  booktitle={ICLR},
  year={2024}
}

@inproceedings{yu2023backdoor,
  title={Backdoor attacks against deep image compression via adaptive frequency trigger},
  author={Yu, Yi and Wang, Yufei and Yang, Wenhan and Lu, Shijian and Tan, Yap-Peng and Kot, Alex C},
  booktitle={CVPR},
  year={2023}
}

@inproceedings{yu2022towards,
  title={Towards robust rain removal against adversarial attacks: A comprehensive benchmark analysis and beyond},
  author={Yu, Yi and Yang, Wenhan and Tan, Yap-Peng and Kot, Alex C},
  booktitle={CVPR},
  year={2022}
}

@article{guo2025pca,
  author    = {Guo, Zhongliang and Lei, Chun Tong and Fang, Lei and Zhao, Shuai and Qian, Yifei and Lin, Jingyu and Wang, Zeyu and Chen, Cunjian and Arandjelovi{\'c}, Ognjen and Lau, Chun Pong},
  title     = {A Gray-Box Attack Against Latent Diffusion Model-Based Image Editing by Posterior Collapse},
  journal   = {IEEE TIFS},
  year      = {2025}
}

@article{chen2026seeing,
  title={Seeing a Watermark through Insects: Cavity Splatting in 3D Gaussian Scenes},
  author={Chen, Yang and Zhang, Qinrui and Yao, Jiamin and Yu, Yi and Kong, Chenqi and Duan, Yueqi and Tan, Yap-Peng},
  journal={arXiv preprint arXiv:2611.35523},
  year={2026}
}

@article{yao2026splatstamp,
  title={SplatStamp: Multi-View Visible Watermarking for Feed-Forward 3D Gaussian Splatting},
  author={Yao, Jiamin and Chen, Yang and Yu, Yi and Tan, Yap-Peng},
  journal={arXiv preprint arXiv:2612.08949},
  year={2026}
}



\clearpage

\section{Appendix-Additional Discussions}

\subsubsection{Positioning of the Proposed Watermark.}
Existing methods focus on owner-side watermark embedding, whereas our work studies an attacker-side problem that has not previously been investigated for feed-forward 3DGS. Thus, this work investigates a fundamentally different security setting: attacker-side test-time invisible watermark injection on frozen feed-forward 3DGS models. The primary contribution of this work lies in formulating a previously unexplored security setting for feed-forward 3DGS, from which we demonstrate how an attacker can reliably manipulate ownership outputs through the rendering pipeline under practical test-time constraints. Moreover, we establish a complete attack framework, including problem formulation, attack evaluation, cross-view generalization, cross-model transferability, and robustness under image distortions.


\subsubsection{Design Rationale of the Proposed Watermark.}


Directly applying conventional attacks to feed-forward 3DGS is ineffective because the perturbation must survive multiple stages, including Gaussian prediction, differentiable rendering, and watermark decoding. Consequently, the optimization objective should simultaneously preserve visual fidelity while maintaining sufficient influence during 3D reconstruction. Based on this observation, the proposed framework combines three complementary components. First, stealthy parameterization constrains perturbations while enabling stable optimization. Second, the margin-based learning enhances robustness against rendering variations. Finally, penalizing image-level and frequency-level discrepancies suppresses visually noticeable artifacts, allowing the injected watermark to remain imperceptible. Therefore, these components develop a pipeline tailored to this new security setting.

\subsubsection{Future Defense of the Proposed Watermark.}


This work focuses on revealing a previously unexplored attacker-side security threat for pretrained feed-forward 3DGS. While we demonstrate that invisible watermarks can be injected at test time through imperceptible context perturbations, defending against such attacks remains an open problem. Existing 3DGS watermark methods are primarily designed for owner-side watermark embedding and therefore do not explicitly consider malicious watermark injection during inference. Developing effective defense mechanisms that can detect, prevent, or remove attacker-side invisible watermarks without degrading rendering quality is an important direction for future research. We hope that our work will facilitate future studies on robust and secure feed-forward 3DGS systems.


\section{Appendix-Additional Experiments}

\subsubsection{Additional Details of Experimental Settings.}
For the two datasets, RealEstate10K consists of real estate videos collected from YouTube, with $7289$ testing scenes. ACID comprises $1972$ testing scenes captured by aerial drones. Both datasets provide per-frame camera parameters. We measure attack success using Bit Accuracy (Bit Acc), the fraction of target watermark bits correctly recovered from the rendered views by the pretrained extractor. We evaluate visual rendering fidelity using standard rendering metrics such as PSNR (Peak Signal-to-Noise Ratio), SSIM (Structural Similarity Index Measure), and LPIPS (Learned Perceptual Image Patch Similarity). Evaluating these metric groups on the rendered novel views captures the central attack trade-off between reliable watermark and visual stealth. We perturb context views and keep all model parameters fixed during test time. All experiments are conducted on a single NVIDIA A$6000$ GPU with the PyTorch toolkit. 

\subsubsection{More Analyses of the Main Results.}

\Cref{tab:main_re10k} and~\Cref{tab:main_ACID} report the bit accuracy of the \emph{No Attack} baseline in the main manuscript, where no target watermark is embedded in clean renderings. Due to the absence of watermark injection, the rendered images contain no information correlated with the attacker-side target message. Therefore, the \emph{No Attack} baseline naturally achieves approximately $50\%$ Bit Accuracy, corresponding to random guessing for binary bit prediction.

\subsubsection{More Visualizations of the Cross-Model Generalization.}
\begin{figure}[t]
\centering
\includegraphics[width=1.0\columnwidth]{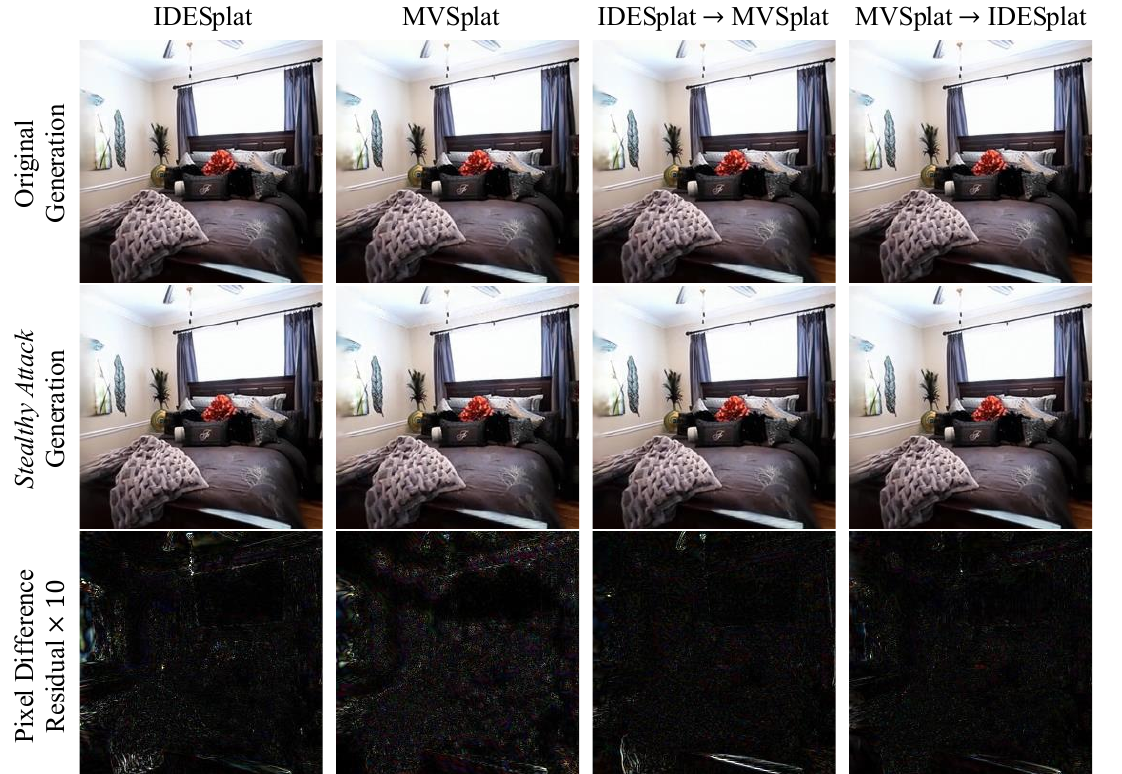}
\caption{Cross-model generalization between IDESplat and MVSplat on RealEstate10K dataset. We show original generation, \emph{Stealthy Attack} generation, and residual images. Pixel differences are amplified by a factor of $10$ for visual effects.}
\label{fig:cross_model}
\end{figure}

\Cref{fig:cross_model} provides qualitative results from the RealEstate10K dataset. The transferred perturbations achieve watermark decoding for IDESplat$\rightarrow$MVSplat and MVSplat$\rightarrow$IDESplat. The residual of pixel difference shows the stealthy appearance changes rather than conspicuous artifacts. These results highlight that the attacker-side watermark can survive model changes, revealing a more practical misuse risk for deployable feed-forward 3DGS systems.


\begin{table}[t]
\centering
\small
\setlength{\tabcolsep}{6pt}
\renewcommand{\arraystretch}{1.1}
   \begin{tabular}{l|cc|c}
   \toprule
  Methods & FPS $\uparrow$ & GPU Mem $\downarrow$ & Bit Acc $\uparrow$ \\
   \midrule
   \emph{Basic Attack}  & 527.1 & 4.86GB & 92.20  \\
   \emph{Stealthy Attack}  & 533.6 & 4.89GB & 93.15 \\
   \bottomrule
   \end{tabular}
\caption{Efficiency analysis and computational costs on \emph{Basic Attack} and \emph{Stealthy Attack}. We report FPS and GPU Memory (GB) on MVSplat for the ACID dataset.}
\label{tab:cost}
\end{table}

\subsubsection{Efficiency Analysis and Computational Cost.}

As shown in~\Cref{tab:cost}, we report FPS (Frames Per Second) for measuring the speed and peak GPU memory allocated during the attack. All measurements are averaged over evaluated scenes on a single GPU. \emph{Stealthy Attack} achieves better bit accuracy for watermarking, with higher efficiency than \emph{Basic Attack} while maintaining comparable GPU memory usage. 




\subsubsection{Effectiveness of Loss Weight.}

\Cref{tab:ablation_margin_weight} evaluates the effect of the loss weight $\lambda$ assigned to the margin-based learning. Increasing $\lambda$ consistently improves both bit accuracy and rendering quality, indicating that a stronger margin-based objective helps stabilize bit-level optimization while maintaining visual fidelity. In particular, increasing $\lambda$ from $0$ to $30$ raises bit accuracy from $97.92\%$ to $99.91\%$ while improving PSNR, SSIM, and LPIPS. This margin-based design reduces excessive perturbation pressure and stabilizes the optimization, which effectively suppresses redundant optimization on already-satisfied bits, thereby yielding rendered views that remain closer to their clean counterparts. Further increasing $\lambda$ to $40$ brings no additional gain, suggesting that the performance has already saturated. Therefore, we set $\lambda$ as $30$ in the final implementation as it provides the best overall trade-off.


\begin{table}[t]
\centering
\small
\setlength{\tabcolsep}{8.6pt}
\renewcommand{\arraystretch}{1.1}
   \begin{tabular}{c|ccccc}
    \toprule
    $\lambda$ & 0  & 10 & 20 & 30 & 40   \\
    \midrule
    Bit Acc $\uparrow$  & 97.92 & 98.75 & 98.75 & 99.91 & 99.91 \\
    PSNR $\uparrow$     & 25.86 & 26.16 & 26.23 & 26.29 &  26.29 \\
    SSIM $\uparrow$     & 0.845 & 0.859 & 0.862 & 0.865 &  0.865 \\
    LPIPS $\downarrow$  & 0.193 & 0.154 & 0.144 & 0.136 &  0.137 \\
    \bottomrule
  \end{tabular}
\caption{Ablation on the loss weight $\lambda$ on the \emph{Stealthy Attack}.}
\label{tab:ablation_margin_weight}
\end{table}

\subsubsection{Effectiveness of Optimization Step.}


\Cref{tab:ablation_step} studies the effect of the optimization step for the \emph{Basic Attack} and \emph{Stealthy Attack} approaches. For the \emph{Basic Attack}, increasing the number of steps improves the bit accuracy to $98.61\%$, while the rendering fidelity gradually degrades. We therefore select $70$ steps as the default setting, since it achieves the best balance between watermark performance and visual quality. The \emph{Stealthy Attack} maintains high bit accuracy across tested steps. Its rendering quality is strongest around $50$ steps and gradually decreases with longer optimization. Accordingly, we set the optimization step to $50$ in the final configuration.



\begin{table}[t]
\centering
\small
\setlength{\tabcolsep}{4.5pt}
\renewcommand{\arraystretch}{1.1}
   \begin{tabular}{l|cccccc}
    \toprule
    \emph{Basic Attack} & 20  & 50 & 70 & 100 & 120  & 150 \\
    \midrule
    Bit Acc $\uparrow$  & 97.56 & 97.56 & 98.61 & 98.61 & 98.61 & 98.61 \\
    PSNR $\uparrow$     & 25.18 & 25.02 & 24.96 & 24.90 & 24.87 & 24.83 \\
    SSIM $\uparrow$     & 0.766 & 0.753 & 0.747 & 0.740 & 0.737 & 0.733 \\
    LPIPS $\downarrow$  & 0.329 & 0.348 & 0.355 & 0.361 & 0.364 & 0.368 \\
    \midrule
    \emph{Stealthy Attack} & 20  & 50 & 70 & 100 & 120  & 150 \\
    \midrule
    Bit Acc $\uparrow$  & 99.26 & 99.91 & 99.91 & 99.91 & 99.91 & 99.91 \\
    PSNR $\uparrow$     & 26.27 & 26.29 & 26.29 & 26.26 & 26.23 & 26.19 \\
    SSIM $\uparrow$     & 0.865 & 0.865 & 0.865 & 0.864 & 0.863 & 0.861 \\
    LPIPS $\downarrow$  & 0.134 & 0.136 & 0.137 & 0.140 & 0.143 & 0.150 \\
    \bottomrule
  \end{tabular}
\caption{Ablation on the number of optimization steps on the \emph{Basic Attack} and \emph{Stealthy Attack}.}
\label{tab:ablation_step}
\end{table}

\end{document}